# RiceNet: An Ensemble-Based Deep Learning Framework with Grad-CAM for Explainable Rice Variant Identification

Md. Nawab Yousuf Ali
Department of Computer Science and Engineering
East West University
Dhaka, Bangladesh
nawab@ewubd.edu

Golam Sorwar
Department of Computer Science and Engineering
Southern Cross University
Australia
golam.sorwar@scu.edu.au

Fahad Ahammed
Department of Computer Science and Engineering
East West University
Dhaka, Bangladesh
fahadahbd@gmail.com

Omor Faruk Shikdar
Department of Computer Science and Engineering
East West University
Dhaka, Bangladesh
omorfaruk549@ewubd.edu

***Abstract*: Rice is one of the major crops harvested around the world. It is the staple food in many countries of the world. There is a plethora of rice variants. Identifying the variant of rice grain is an important task for harvesting rice and creating new climate-resilient variants. The goal of this study is to leverage deep learning techniques to create a system that can detect a variety of rice on its own. A dataset of 19 thousand images comprising of 38 distinct rice variants was utilized for model training and evaluation. Three pre-trained convolutional neural networks (CNNs): DenseNet201, InceptionV3, and EfficientNetB4 were employed, with EfficientNetB4 exclusively integrated into an ensemble model. The images were pre-processed prior training. To fine tune the models, some of the layers of the model were frozen and hyperparameter tuning was performed. The ensemble model achieved the highest accuracy of 99.59%, which is the best result among all the models. To enhance model interpretability, Gradient-weighted Class Activation Mapping (Grad-CAM) was integrated, providing visual explanations of classification decisions.**

## I. INTRODUCTION

Rice, a staple food for more than 50% of the world population is a critical crop for ensuring food security [1]. Rice harvesting is the main cornerstone of many agriculture-based countries [2] and livelihood of millions of farmers depends on the good harvest of rice. To combat the drastic change of climate, inventing new climate resilient rice variants that can provide good harvests even in harsher conditions is crucial [3]. There are many different varieties of rice, approximately 40,000 rice varieties are cultivated globally [4]. Accurate identification and classification of these varieties are essential for maintaining quality, preventing fraud, and supporting the progress of agricultural research [5]. Classifying rice varieties is challenging because the morphological differences between them are often subtle and difficult to distinguish with the naked eye. The whole process can be a lot faster by making the process automatic using artificial intelligence.

Deep learning is an effective method for image classification tasks. Especially transfer learning techniques where pre-trained model trained on various large datasets are deployed for classification tasks [6]. DenseNet201 and InceptionV3 are two of the most effective deep learning models. These two models have achieved high performance in agricultural research. The architecture of each model allows them to be versatile. The subtle differences in the shape of rice grains can be captured and meaningful features can be extracted from images by leveraging these models. The existing works don’t cover much of the rice variants. Most of the studies focus on five different types of rice at best. A model capable of classifying even more rice variants will be more effective. Explainable AI (XAI) hasn’t been utilized in this sector either. XAI plays a crucial role in interpreting models’ predictions.

In this research, a dataset with 38 classes consisting of 19,000 images were utilized. Augmentation was applied to make the model more robust. Rotation, shear range, and flips methods were utilized for augmentation. Prior training the model, the dataset was thoroughly pre-processed and splitted into train-test-validation set. Both models that were deployed mainly acted as feature extractors and only their final block of the convolutional layer was trainable. We placed our own custom model on top of those pre-trained models for final classification. We trained both models using both the original image and the augmented image. To enhance model performance, we adopted ensemble technique, and DenseNet201, InceptionV3, and EfficientNetB4 acted as a single model. We evaluate each model’s performance using four evaluation metrics. Then we integrated XAI named Grad-CAM into our best model to generate a heatmap that highlights the areas that are mainly responsible for that prediction, meaning it highlights the affected area.

The remainder of the paper is structured as follows: A thorough analysis of current research in this area is provided in Section II. Section III provides the technique and its specifics. The findings of the study and the model comparison are shown in Section IV. Section V concludes with some concluding remarks and ideas for potential future works.

## II. RELATED WORK

In this section, we review the significant studies that have been done in this field. A study conducted by Lvproposed a new model based on the ConvNeXt framework for detecting rice types, enhancing identification efficiency [7]. The integrated Convolutional Block Attention Module (CBAM) & Partial Convolution model achieved an average accuracy of 94.69%, outperforming the baseline ConvNeXt in both accuracy and efficiency. The main limitation of the study is the model complexity, the model may not perform well for resource constraints edge devices which is a big concern for real life implementation. In another study proposed by Kalita focused on classifying Joha rice varieties using image analysis techniques and deep learning methods [8]. The study employs convolutional neural networks (CNN) for accurate classification, and it achieved 96% accuracy. Various image processing techniques, including filtering and morphological operations are utilized to enhance image quality. The main drawbacks of this study are that it only focuses on two classes, and it relies too heavily on image quality for training the model. Capturing images in optimal condition is quite challenging in real life and the model may not perform well in that scenario.

The research proposed by Koklu focused on classifying five rice varieties based on their distinct features like texture, shape, and color [9]. A dataset of 75,000 grain images was utilized, with 106 features extracted for analysis. Classification models achieved high accuracy rates: 99.87% for ANN, 99.95% for DNN, and 100% for CNN. The shortcomings of this study are it focuses only on five classes and potential model overfitting since the models. The paper does not address how these models would perform outside the controlled conditions of the study. Xia and el., in their research developed a fully connected neural network for classifying rice grains [10]. They created a new dataset of 5 distinct rice variants with almost 3000 images for each class. They created a multi-stage classification structure inspired by a decision tree. They utilized various optimizers as well. The model achieved the best result of 99.48% accuracy using the Nadam optimizer. The study primarily focuses on changing training modes and preprocessing methods to improve accuracy, other alternative approaches can be explored that could further boost performance. The study conducted by Verma explored the application of hybrid Convolutional Neural Network (CNN) models, such as AlexNet, ResNet50, and EfficientNet-b1 to classify five major rice varieties grown in Turkey based on 75,000 grain photographs [11]. By enhancing training with preprocessing and optimization techniques, EfficientNet-b1 stands out with a remarkable accuracy of 99.87%, surpassing AlexNet and ResNet50. They applied Multiscale Feature Extraction leveraging SegFormer which replaces the conventional CNN backbone with a pure transformer encoder. This study only covered five types of rice variants, and it does not address the computational demands of the hybrid model, which may pose challenges for implementation in resource-constrained environments.

This work advances the state of the art by optimized ensemble framework which synergizes fine-tuned pre-trained models to outperform standalone models while ensuring computational efficiency on an extensive dataset that contains 38 rice variants. Critically, integrating Grad-CAM offers interpretable insights into feature relevance.

## III. RESEARCH METHODOLOGY

Fig.1 illustrates the methodology of this research. The first step of the research was data acquisition. The acquired dataset has 19000 images for 38 classes [11]. After augmentation, the number of images were 75,000. First, the background of the images was removed. Then images were rescaled and center cropped. After applying standardization, they were converted to tensors. DenseNet201 and InceptionV3 models were employed for classification. They were fine-tuned and only their final convolutional layers were trainable. A shallow custom model was placed on top of them for final classification. We also deployed an Ensemble model where EfficientNetB4 was employed alongside DenseNet201 and InceptionV3. The decision-making criteria of the ensemble model was soft voting. The model’s performance was then compared in order to find the best model based on various evaluation metrics such as accuracy, precision recall and F1 score.

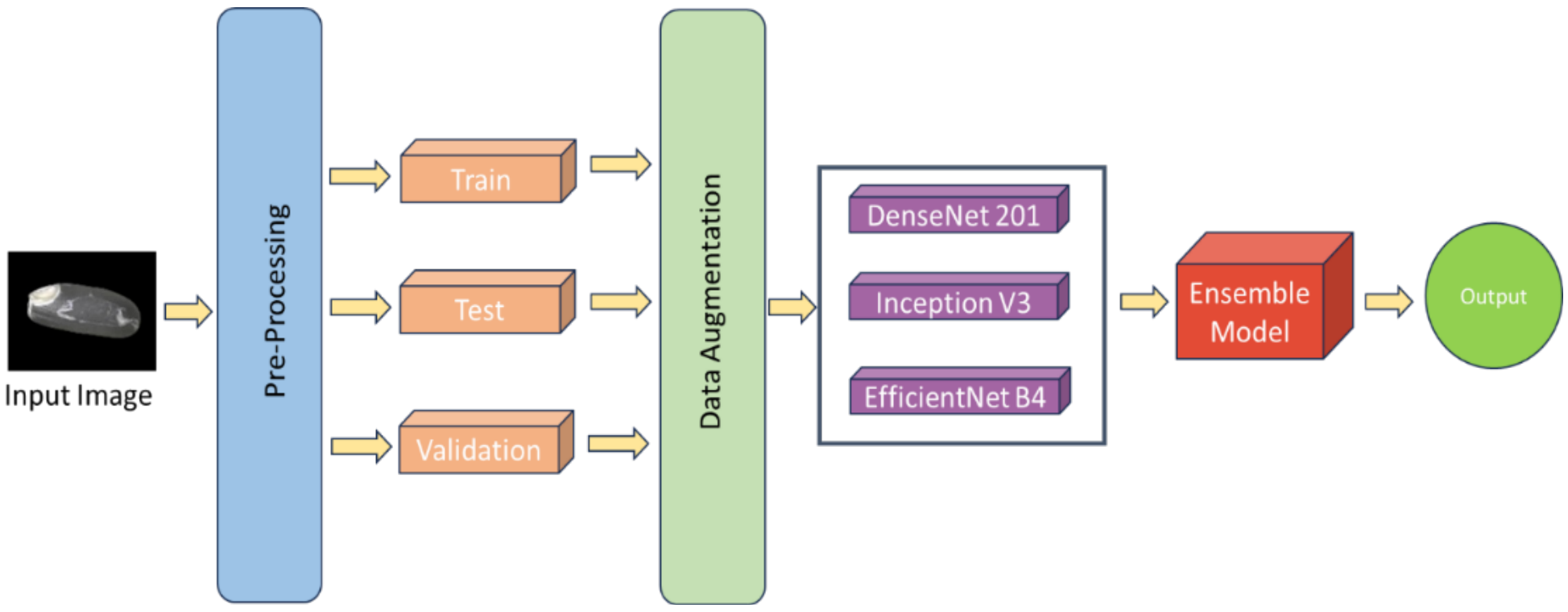

Fig. 1. Methodology

### *A. Dataset and pre-processing:*

The 38 classes in the dataset are: BD33, BD30, BD39, BD56, BD93, BD91, BD49, BD51, BD52, BD76, BD95, BD57, BD87, BD70, BD85, BD72, BD79, BD75, Binadhan7, Binadhan8, Binadhan10, Binadhan11, Binadhan12, Binadhan14, Binadhan16, Binadhan17, Binadhan19, Binadhan20, Binadhan21, Binadhan23, Binadhan24, Binadhan25, Binadhan26, BR22, BR23, BRRI67, BRRI74, and BRRI102, which is presented in Fig. 2. There are 19,000 images in total and after augmentation the number of images were 75,000. The preprocessing steps, namely background removal, re-scaling, center cropping, standardization, and conversion to tensor, were taken to prepare the dataset for training the model. The dataset was then split into 70% for training, 10 % for validation and 20% for testing respectively.

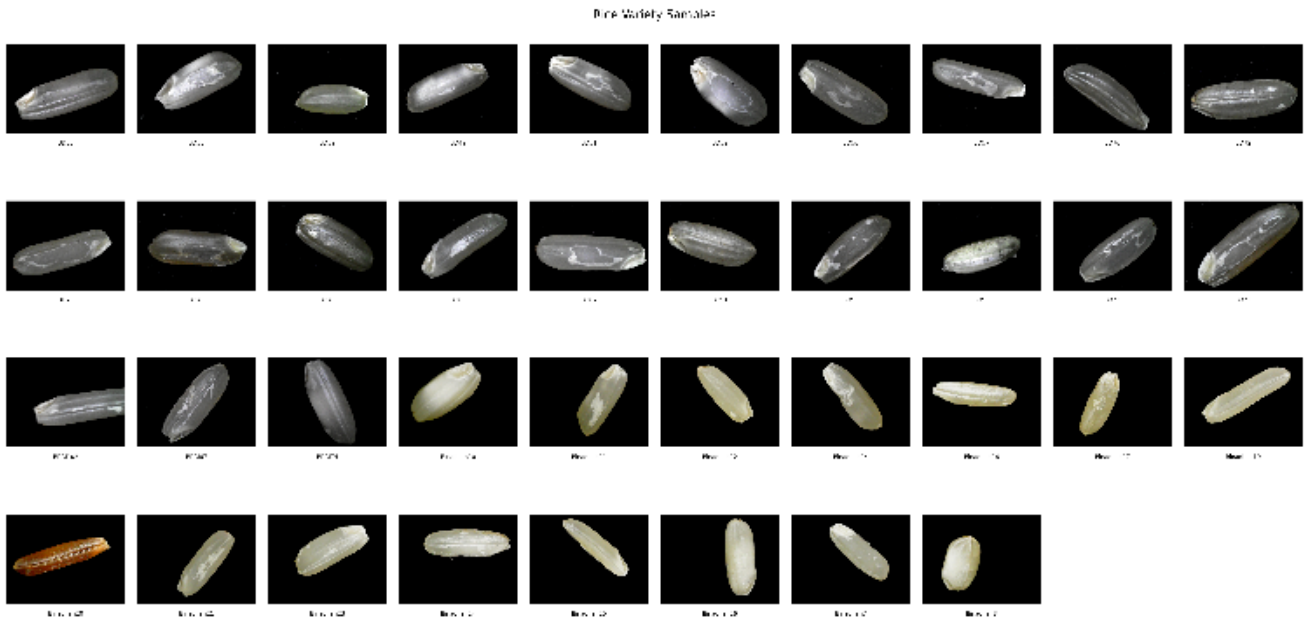

Fig. 2. Sample of each class in the dataset

## *B. Pre-trained Deep Learning Models (Transfer Learning):*

### *I. DenseNet201*

DenseNet201 stands out due to its extensive interlayer connections. Its several dense blocks promote feature reuse and mitigate the vanishing gradient problem by connecting each layer to every other layer in a feed-forward fashion. DenseNet201 has 201 layers in total, including transition layers to help control the number of feature mappings and tightly coupled convolutional layers inside dense blocks.

### *II. InceptionV3*

InceptionV3 is an extremely effective model for transfer learning. There are 48 levels in InceptionV3. The model's primary constituents are auxiliary classifiers, reduction modules, asynchronous branching, $1 \times 1$ convolution, and inception modules. Modules from Inception branch off in many directions. The vanishing gradient descent problem is handled by auxiliary classifiers and reduction modules down sample features.

### *III. Ensemble Model*

The ensemble technique combines various models together to enhance performance. There are multiple methods that can be used such as stacking, bagging (hard voting) or soft voting. In this study, we utilized the soft voting method and created an ensemble model using DenseNet201, InceptionV3 and EfficientNet B4 illustrated in Fig 3. Soft voting determines the average probabilities for each class to aggregate predictions and then selects the winner with the highest weighted probability.

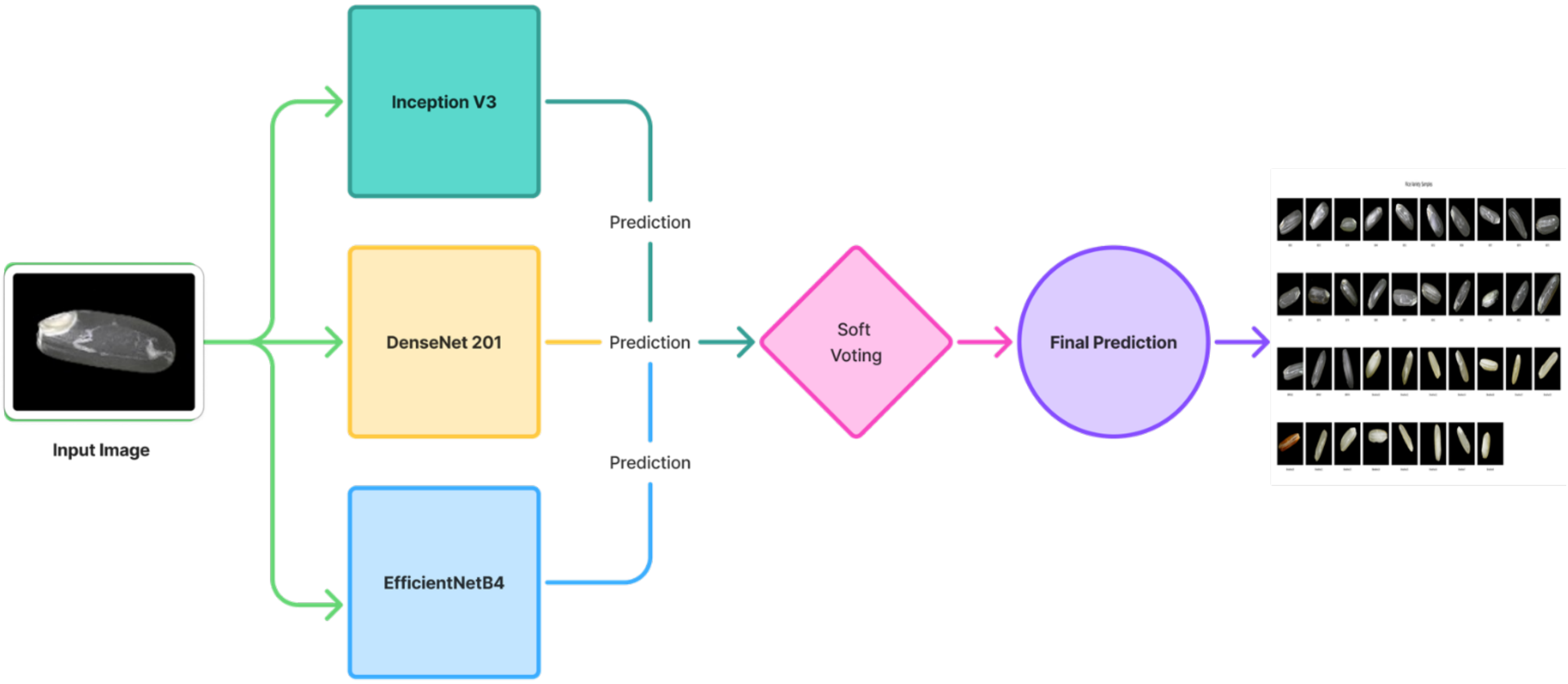

Fig. 3. Ensemble Model

### *IV. Custom Model*

Our four-layer custom model was built and placed on top of InceptionV3 and DenseNet201. The simplified architecture of our model is: Global Average Pooling (GAP)→ Dense Layer→ Final Dense Layer. Equation for each layer as follows:

$$\text{GAP (F)} = \frac{1}{H \times N} \sum_{i=1}^{H} F_{ijc} \sum_{i=1}^{W} F_{ijc} \text{ ...........(1)}$$

Equation (1) is for, Global Average Pooling (GAP), the first layer, it calculates the average of every value in every feature map. GAP calculates the average for each channel on a feature map F of size $H \times W \times C$ (height, width, and channels)

$$h^1 = \text{ReLU}(W_1 . z + b_1) \text{ .......... (2)}$$

Equation (2) is for the Dense layer with 1024 units and ReLU activation. Let $z$ be the output from the GAP layer (a vector of size $C$).

$W_1$ is a weight matrix of size $1024 \text{ x } C$,

$b_1$ is a bias vector of size 1024

ReLU is the activation function

$$h_2 = \text{Dropout}(h_1) \text{ ......... (3)}$$

Equation (3) is for the, Dropout layer with a dropout rate of 0.5; during training, some elements of $h_1$ are randomly set to 0 with probability 0.5, while others are scaled by $\frac{1}{1-0.5} = 2$ to maintain the expected sum.

$$y = \text{Softmax}(W_2 . h_2 + b_2) \text{ .......... (4)}$$

Equation (4) is for the final layer, a Dense layer with 10 units (number of classes) and softmax activation is applied to produce the final classification probabilities

$h_2$ is the output of the third layer

$W_2$ is a weight matrix of size $10 \text{x} 1024$

$b_2$ is a bias vector of size 10

$$y = \text{Sotmax}(W_2.\text{Dropout}(\text{ReLU}(W_1.\text{GAP}(F)+b_1))+b_2) \text{ ....(5)}$$

Equation (5) is the final output of the model.

### *V. Hyperparameter Tuning*

Hyperparameter tuning is a key part of our study. We tweaked the pre-trained models and froze all their layers except for their last convolution layer. Hyperparameter tuning can greatly affect the model performance. Batch size means the number of data points sent in each iteration of model training. A large batch size can make the training shorter but require more memory. Learning rate determines how fast the model will converge. Since, the raw image model needs to learn on its own, we made the learning rate half than when we trained with mask overlaid image. Optimizer adjusts the weights of the network based on the loss function and gradients. The Scheduler adjusts the learning rate during training based on criteria. We have used smaller step sizes and gamma for training raw images. Epochs means the total number of times the whole dataset will pass through the model. Higher epochs might be necessary for better results. Patience means how many epochs to wait for improvement of a model, if it’s not improved training will be stopped. It’s important to stop wasting memory resources. We have used grid search to find the best possible value for each hyperparameter. Table I represents the hyperparameter values used in our study.

TABLE-I. Hyper Parameter Tuning

| Hyperparameter | Value |
| --- | --- |
| Optimizer | Adam |
| Loss Function | Categorical Crossentropy |
| Metrics | Accuracy |
| Learning Rate Scheduler | .0001 (value will be divided by 10 after every 5 epoch |
| Batch Size | 10 |
| Epochs | 50 |
| Early Stopping (Patience) | 10 |

### *VI. Gradient-Weighted Class Activation Mapping (Grad-CAM)*

Grad-CAM is an extremely effective XAI method. Its goal is to visualize where a CNN is looking when making a decision, especially in terms of which parts of the image are influencing the model’s predictions. A forward and a backward pass is done in order to gradient calculation and to generate heatmaps. The equation for Grad-CAM is as follows:

For $k^{th}$ filter, the feature map is $A^k$ , $y^c$ is the score for class c, global average of the gradient is,

$$a_c^k = \frac{1}{z} \sum_{i,j} \frac{\Delta y_c}{\Delta A^k} \text{ ……….(6)}$$

Class activation map $L_{\text{Grad-CAM}} = \text{ReLU}(\sum_k a_c^k \cdot A^k)$…….(7)

## IV. EXPERIMENTAL RESULTS

Table II represents the precision, recall, F1-score and accuracy metrics values of all three models for both augmented images and original images. The performance of every model is high. The models performed better when they were trained with augmented image. The accuracy of each model increased by 7-9 % when they were trained with augmented images. Among all the models, the Ensemble model performed the best, achieving an accuracy of 92.82% when trained with original images and an impressive 99.59% when trained with augmented images. This clearly indicates the effectiveness of both ensemble and augmentation techniques for improving the model’s performance and making them more robust. DenseNet201 achieved the second highest accuracy of 96.46%, while InceptionV3 achieved an accuracy of 94.55%. The ensemble model outperforms all other models because it utilizes all three models together. Due to different architectures, different models are capable of classifying any particular class more accurately over the others. Even though both DenseNet201 and InceptionV3 have very similar accuracy, the images that they misclassified aren’t the same. InceptionV3 has correctly identified some images that DenseNet201 has misclassified. This is the strength of the Ensemble model. Since it leveraged ‘Soft Voting’, even if one of the models misclassifies the rest of the model identifying it correctly would rectify those mistakes.

TABLE-II. Model Performance

| **Models** | **Original** | | **Augmented** | |
| --- | --- | --- | --- | --- |
| | **Test Loss** | **Test Accuracy (%)** | **Test Loss** | **Test Accuracy (%)** |
| DenseNet201 | 0.5241 | 88.94 | 0.1975 | 96.46 |
| Inception V3 | 0.6802 | 85.84 | 0.2571 | 94.55 |
| Ensemble Model | 0.4322 | 92.82 | 0.1462 | 99.59 |

Fig. 4 depicts the accuracy and loss during the training and validation phases of the Ensemble model. It indicates a steady increase in the accuracy both during training and validation while a steady decrease in loss. We can see the difference between training and validation accuracy is minimal. It indicates the model isn’t overfitted. The same thing can be observed for the loss score.

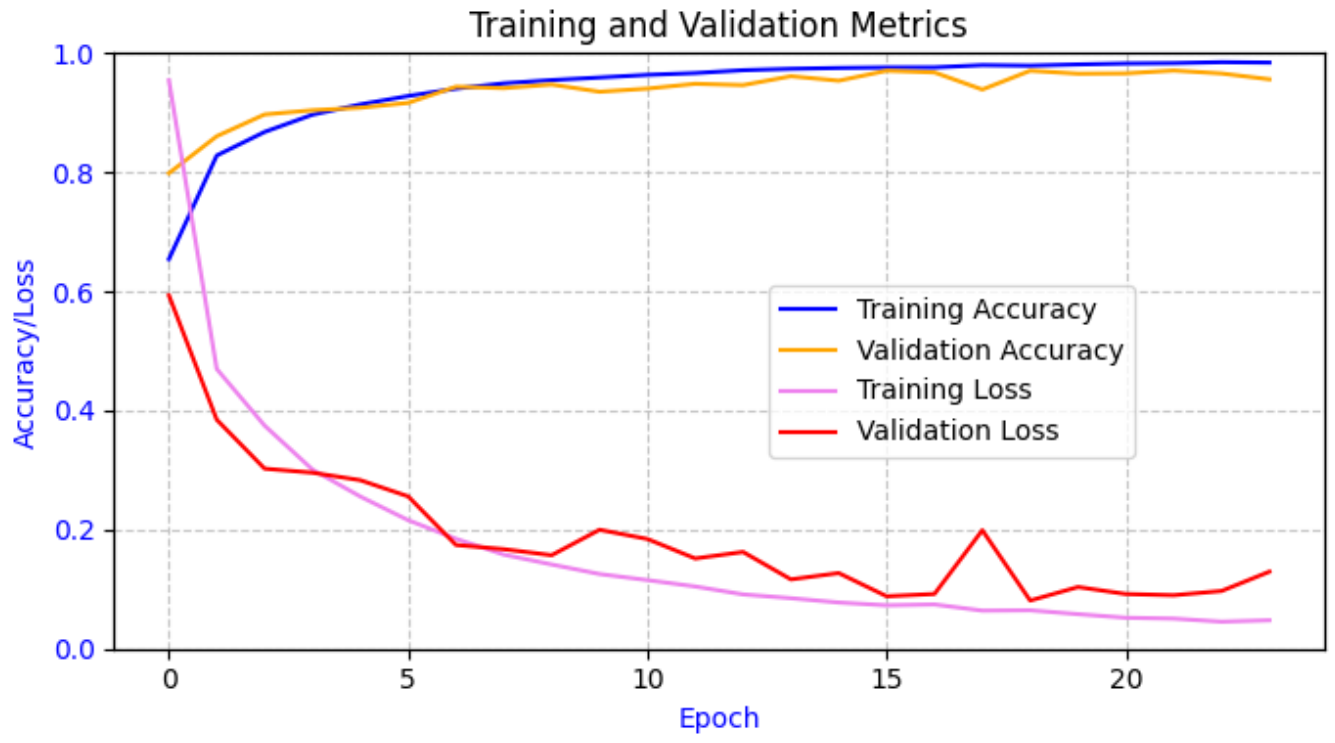

Fig. 4. Training and Validation accuracy, loss of Ensemble Model

The confusion matrix for the Ensemble Model is presented in Fig. 5. We can see that the number of misclassified images for each class is quite low. Only 58 images have been misclassified among 13,171 images. The highest number of misclassifications for a single class 16, for the Binadhan 8 class, where 13 of the images have been misclassified as Binadhan 10. This happened due to high morphological similarities between both classes. Fig. 6 shows the Receiver-operating characteristic curve (ROC) of the Ensemble Model. It demonstrates that the Ensemble Model can distinguish between each class pretty well. The Area Under the Curve (AUC) score of each class is 1, the highest possible score.

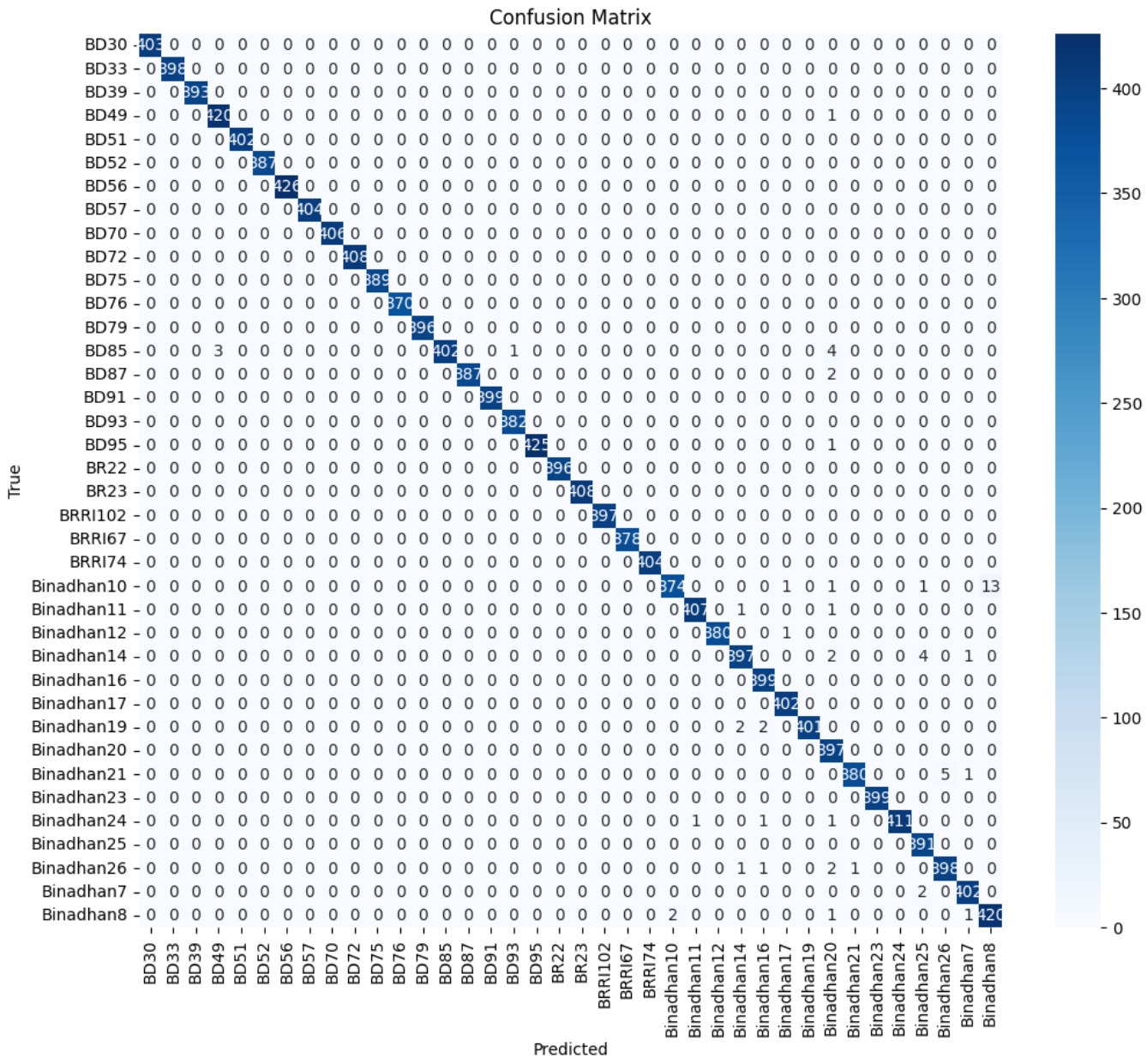

| True \ Predicted | BD30 | BD33 | BD39 | BD49 | BD51 | BD52 | BD56 | BD57 | BD70 | BD72 | BD75 | BD76 | BD79 | BD85 | BD87 | BD91 | BD93 | BD95 | BR22 | BR23 | BRRI102 | BRRI67 | BRRI74 |
|---|---|---|---|---|---|---|---|---|---|---|---|---|---|---|---|---|---|---|---|---|---|---|---|
| BD30 | 403 | 0 | 0 | 0 | 0 | 0 | 0 | 0 | 0 | 0 | 0 | 0 | 0 | 0 | 0 | 0 | 0 | 0 | 0 | 0 | 0 | 0 | 0 |
| BD33 | 0 | 398 | 0 | 0 | 0 | 0 | 0 | 0 | 0 | 0 | 0 | 0 | 0 | 0 | 0 | 0 | 0 | 0 | 0 | 0 | 0 | 0 | 0 |
| BD39 | 0 | 0 | 393 | 0 | 0 | 0 | 0 | 0 | 0 | 0 | 0 | 0 | 0 | 0 | 0 | 0 | 0 | 0 | 0 | 0 | 0 | 0 | 0 |
| BD49 | 0 | 0 | 0 | 420 | 0 | 0 | 0 | 0 | 0 | 0 | 0 | 0 | 0 | 0 | 0 | 0 | 0 | 0 | 0 | 0 | 0 | 0 | 0 |
| BD51 | 0 | 0 | 0 | 0 | 402 | 0 | 0 | 0 | 0 | 0 | 0 | 0 | 0 | 0 | 0 | 0 | 0 | 0 | 0 | 0 | 0 | 0 | 0 |
| BD52 | 0 | 0 | 0 | 0 | 0 | 387 | 0 | 0 | 0 | 0 | 0 | 0 | 0 | 0 | 0 | 0 | 0 | 0 | 0 | 0 | 0 | 0 | 0 |
| BD56 | 0 | 0 | 0 | 0 | 0 | 0 | 426 | 0 | 0 | 0 | 0 | 0 | 0 | 0 | 0 | 0 | 0 | 0 | 0 | 0 | 0 | 0 | 0 |
| BD57 | 0 | 0 | 0 | 0 | 0 | 0 | 0 | 404 | 0 | 0 | 0 | 0 | 0 | 0 | 0 | 0 | 0 | 0 | 0 | 0 | 0 | 0 | 0 |
| BD70 | 0 | 0 | 0 | 0 | 0 | 0 | 0 | 0 | 406 | 0 | 0 | 0 | 0 | 0 | 0 | 0 | 0 | 0 | 0 | 0 | 0 | 0 | 0 |
| BD72 | 0 | 0 | 0 | 0 | 0 | 0 | 0 | 0 | 0 | 408 | 0 | 0 | 0 | 0 | 0 | 0 | 0 | 0 | 0 | 0 | 0 | 0 | 0 |
| BD75 | 0 | 0 | 0 | 0 | 0 | 0 | 0 | 0 | 0 | 0 | 389 | 0 | 0 | 0 | 0 | 0 | 0 | 0 | 0 | 0 | 0 | 0 | 0 |
| BD76 | 0 | 0 | 0 | 0 | 0 | 0 | 0 | 0 | 0 | 0 | 0 | 370 | 0 | 0 | 0 | 0 | 0 | 0 | 0 | 0 | 0 | 0 | 0 |
| BD79 | 0 | 0 | 0 | 0 | 0 | 0 | 0 | 0 | 0 | 0 | 0 | 0 | 396 | 0 | 0 | 0 | 0 | 0 | 0 | 0 | 0 | 0 | 0 |
| BD85 | 0 | 0 | 0 | 3 | 0 | 0 | 0 | 0 | 0 | 0 | 0 | 0 | 0 | 402 | 0 | 0 | 1 | 0 | 0 | 0 | 0 | 0 | 0 |
| BD87 | 0 | 0 | 0 | 0 | 0 | 0 | 0 | 0 | 0 | 0 | 0 | 0 | 0 | 0 | 387 | 0 | 0 | 0 | 0 | 0 | 0 | 0 | 0 |
| BD91 | 0 | 0 | 0 | 0 | 0 | 0 | 0 | 0 | 0 | 0 | 0 | 0 | 0 | 0 | 0 | 399 | 0 | 0 | 0 | 0 | 0 | 0 | 0 |
| BD93 | 0 | 0 | 0 | 0 | 0 | 0 | 0 | 0 | 0 | 0 | 0 | 0 | 0 | 0 | 0 | 0 | 382 | 0 | 0 | 0 | 0 | 0 | 0 |
| BD95 | 0 | 0 | 0 | 0 | 0 | 0 | 0 | 0 | 0 | 0 | 0 | 0 | 0 | 0 | 0 | 0 | 0 | 425 | 0 | 0 | 0 | 0 | 0 |
| BR22 | 0 | 0 | 0 | 0 | 0 | 0 | 0 | 0 | 0 | 0 | 0 | 0 | 0 | 0 | 0 | 0 | 0 | 0 | 396 | 0 | 0 | 0 | 0 |
| BR23 | 0 | 0 | 0 | 0 | 0 | 0 | 0 | 0 | 0 | 0 | 0 | 0 | 0 | 0 | 0 | 0 | 0 | 0 | 0 | 408 | 0 | 0 | 0 |
| BRRI102 | 0 | 0 | 0 | 0 | 0 | 0 | 0 | 0 | 0 | 0 | 0 | 0 | 0 | 0 | 0 | 0 | 0 | 0 | 0 | 0 | 397 | 0 | 0 |
| BRRI67 | 0 | 0 | 0 | 0 | 0 | 0 | 0 | 0 | 0 | 0 | 0 | 0 | 0 | 0 | 0 | 0 | 0 | 0 | 0 | 0 | 0 | 378 | 0 |
| BRRI74 | 0 | 0 | 0 | 0 | 0 | 0 | 0 | 0 | 0 | 0 | 0 | 0 | 0 | 0 | 0 | 0 | 0 | 0 | 0 | 0 | 0 | 0 | 404 |
| Binadhan10 | 0 | 0 | 0 | 0 | 0 | 0 | 0 | 0 | 0 | 0 | 0 | 0 | 0 | 0 | 0 | 0 | 0 | 0 | 0 | 0 | 0 | 0 | 0 |
| Binadhan11 | 0 | 0 | 0 | 0 | 0 | 0 | 0 | 0 | 0 | 0 | 0 | 0 | 0 | 0 | 0 | 0 | 0 | 0 | 0 | 0 | 0 | 0 | 0 |
| Binadhan12 | 0 | 0 | 0 | 0 | 0 | 0 | 0 | 0 | 0 | 0 | 0 | 0 | 0 | 0 | 0 | 0 | 0 | 0 | 0 | 0 | 0 | 0 | 0 |
| Binadhan14 | 0 | 0 | 0 | 0 | 0 | 0 | 0 | 0 | 0 | 0 | 0 | 0 | 0 | 0 | 0 | 0 | 0 | 0 | 0 | 0 | 0 | 0 | 0 |
| Binadhan16 | 0 | 0 | 0 | 0 | 0 | 0 | 0 | 0 | 0 | 0 | 0 | 0 | 0 | 0 | 0 | 0 | 0 | 0 | 0 | 0 | 0 | 0 | 0 |
| Binadhan17 | 0 | 0 | 0 | 0 | 0 | 0 | 0 | 0 | 0 | 0 | 0 | 0 | 0 | 0 | 0 | 0 | 0 | 0 | 0 | 0 | 0 | 0 | 0 |
| Binadhan19 | 0 | 0 | 0 | 0 | 0 | 0 | 0 | 0 | 0 | 0 | 0 | 0 | 0 | 0 | 0 | 0 | 0 | 0 | 0 | 0 | 0 | 0 | 0 |
| Binadhan20 | 0 | 0 | 0 | 0 | 0 | 0 | 0 | 0 | 0 | 0 | 0 | 0 | 0 | 0 | 0 | 0 | 0 | 0 | 0 | 0 | 0 | 0 | 0 |
| Binadhan21 | 0 | 0 | 0 | 0 | 0 | 0 | 0 | 0 | 0 | 0 | 0 | 0 | 0 | 0 | 0 | 0 | 0 | 0 | 0 | 0 | 0 | 0 | 0 |
| Binadhan23 | 0 | 0 | 0 | 0 | 0 | 0 | 0 | 0 | 0 | 0 | 0 | 0 | 0 | 0 | 0 | 0 | 0 | 0 | 0 | 0 | 0 | 0 | 0 |
| Binadhan24 | 0 | 0 | 0 | 0 | 0 | 0 | 0 | 0 | 0 | 0 | 0 | 0 | 0 | 0 | 0 | 0 | 0 | 0 | 0 | 0 | 0 | 0 | 0 |
| Binadhan25 | 0 | 0 | 0 | 0 | 0 | 0 | 0 | 0 | 0 | 0 | 0 | 0 | 0 | 0 | 0 | 0 | 0 | 0 | 0 | 0 | 0 | 0 | 0 |
| Binadhan26 | 0 | 0 | 0 | 0 | 0 | 0 | 0 | 0 | 0 | 0 | 0 | 0 | 0 | 0 | 0 | 0 | 0 | 0 | 0 | 0 | 0 | 0 | 0 |
| Binadhan7 | 0 | 0 | 0 | 0 | 0 | 0 | 0 | 0 | 0 | 0 | 0 | 0 | 0 | 0 | 0 | 0 | 0 | 0 | 0 | 0 | 0 | 0 | 0 |
| Binadhan8 | 0 | 0 | 0 | 0 | 0 | 0 | 0 | 0 | 0 | 0 | 0 | 0 | 0 | 0 | 0 | 0 | 0 | 0 | 0 | 0 | 0 | 0 | 0 |

| True \ Predicted | Binadhan10 | Binadhan11 | Binadhan12 | Binadhan14 | Binadhan16 | Binadhan17 | Binadhan19 | Binadhan20 | Binadhan21 | Binadhan23 | Binadhan24 | Binadhan25 | Binadhan26 | Binadhan7 | Binadhan8 |
|---|---|---|---|---|---|---|---|---|---|---|---|---|---|---|---|
| BD30 | 0 | 0 | 0 | 0 | 0 | 0 | 0 | 0 | 0 | 0 | 0 | 0 | 0 | 0 | 0 |
| BD33 | 0 | 0 | 0 | 0 | 0 | 0 | 0 | 0 | 0 | 0 | 0 | 0 | 0 | 0 | 0 |
| BD39 | 0 | 0 | 0 | 0 | 0 | 0 | 0 | 0 | 0 | 0 | 0 | 0 | 0 | 0 | 0 |
| BD49 | 0 | 0 | 0 | 0 | 0 | 0 | 0 | 1 | 0 | 0 | 0 | 0 | 0 | 0 | 0 |
| BD51 | 0 | 0 | 0 | 0 | 0 | 0 | 0 | 0 | 0 | 0 | 0 | 0 | 0 | 0 | 0 |
| BD52 | 0 | 0 | 0 | 0 | 0 | 0 | 0 | 0 | 0 | 0 | 0 | 0 | 0 | 0 | 0 |
| BD56 | 0 | 0 | 0 | 0 | 0 | 0 | 0 | 0 | 0 | 0 | 0 | 0 | 0 | 0 | 0 |
| BD57 | 0 | 0 | 0 | 0 | 0 | 0 | 0 | 0 | 0 | 0 | 0 | 0 | 0 | 0 | 0 |
| BD70 | 0 | 0 | 0 | 0 | 0 | 0 | 0 | 0 | 0 | 0 | 0 | 0 | 0 | 0 | 0 |
| BD72 | 0 | 0 | 0 | 0 | 0 | 0 | 0 | 0 | 0 | 0 | 0 | 0 | 0 | 0 | 0 |
| BD75 | 0 | 0 | 0 | 0 | 0 | 0 | 0 | 0 | 0 | 0 | 0 | 0 | 0 | 0 | 0 |
| BD76 | 0 | 0 | 0 | 0 | 0 | 0 | 0 | 0 | 0 | 0 | 0 | 0 | 0 | 0 | 0 |
| BD79 | 0 | 0 | 0 | 0 | 0 | 0 | 0 | 0 | 0 | 0 | 0 | 0 | 0 | 0 | 0 |
| BD85 | 0 | 0 | 0 | 0 | 0 | 0 | 0 | 4 | 0 | 0 | 0 | 0 | 0 | 0 | 0 |
| BD87 | 0 | 0 | 0 | 0 | 0 | 0 | 0 | 2 | 0 | 0 | 0 | 0 | 0 | 0 | 0 |
| BD91 | 0 | 0 | 0 | 0 | 0 | 0 | 0 | 0 | 0 | 0 | 0 | 0 | 0 | 0 | 0 |
| BD93 | 0 | 0 | 0 | 0 | 0 | 0 | 0 | 0 | 0 | 0 | 0 | 0 | 0 | 0 | 0 |
| BD95 | 0 | 0 | 0 | 0 | 0 | 0 | 0 | 1 | 0 | 0 | 0 | 0 | 0 | 0 | 0 |
| BR22 | 0 | 0 | 0 | 0 | 0 | 0 | 0 | 0 | 0 | 0 | 0 | 0 | 0 | 0 | 0 |
| BR23 | 0 | 0 | 0 | 0 | 0 | 0 | 0 | 0 | 0 | 0 | 0 | 0 | 0 | 0 | 0 |
| BRRI102 | 0 | 0 | 0 | 0 | 0 | 0 | 0 | 0 | 0 | 0 | 0 | 0 | 0 | 0 | 0 |
| BRRI67 | 0 | 0 | 0 | 0 | 0 | 0 | 0 | 0 | 0 | 0 | 0 | 0 | 0 | 0 | 0 |
| BRRI74 | 0 | 0 | 0 | 0 | 0 | 0 | 0 | 0 | 0 | 0 | 0 | 0 | 0 | 0 | 0 |
| Binadhan10 | 374 | 0 | 0 | 0 | 0 | 1 | 0 | 1 | 0 | 0 | 0 | 1 | 0 | 0 | 13 |
| Binadhan11 | 0 | 407 | 0 | 1 | 0 | 0 | 0 | 1 | 0 | 0 | 0 | 0 | 0 | 0 | 0 |
| Binadhan12 | 0 | 0 | 380 | 0 | 0 | 1 | 0 | 0 | 0 | 0 | 0 | 0 | 0 | 0 | 0 |
| Binadhan14 | 0 | 0 | 0 | 397 | 0 | 0 | 0 | 2 | 0 | 0 | 0 | 4 | 0 | 1 | 0 |
| Binadhan16 | 0 | 0 | 0 | 0 | 399 | 0 | 0 | 0 | 0 | 0 | 0 | 0 | 0 | 0 | 0 |
| Binadhan17 | 0 | 0 | 0 | 0 | 0 | 402 | 0 | 0 | 0 | 0 | 0 | 0 | 0 | 0 | 0 |
| Binadhan19 | 0 | 0 | 0 | 2 | 2 | 0 | 401 | 0 | 0 | 0 | 0 | 0 | 0 | 0 | 0 |
| Binadhan20 | 0 | 0 | 0 | 0 | 0 | 0 | 0 | 397 | 0 | 0 | 0 | 0 | 0 | 0 | 0 |
| Binadhan21 | 0 | 0 | 0 | 0 | 0 | 0 | 0 | 0 | 380 | 0 | 0 | 0 | 5 | 1 | 0 |
| Binadhan23 | 0 | 0 | 0 | 0 | 0 | 0 | 0 | 0 | 0 | 399 | 0 | 0 | 0 | 0 | 0 |
| Binadhan24 | 0 | 1 | 0 | 0 | 1 | 0 | 0 | 1 | 0 | 0 | 411 | 0 | 0 | 0 | 0 |
| Binadhan25 | 0 | 0 | 0 | 0 | 0 | 0 | 0 | 0 | 0 | 0 | 0 | 391 | 0 | 0 | 0 |
| Binadhan26 | 0 | 0 | 0 | 1 | 1 | 0 | 0 | 2 | 1 | 0 | 0 | 0 | 398 | 0 | 0 |
| Binadhan7 | 0 | 0 | 0 | 0 | 0 | 0 | 0 | 0 | 0 | 0 | 0 | 2 | 0 | 402 | 0 |
| Binadhan8 | 2 | 0 | 0 | 0 | 0 | 0 | 0 | 1 | 0 | 0 | 0 | 0 | 0 | 1 | 420 |

Fig. 5. Confusion Matrix of Ensemble Model

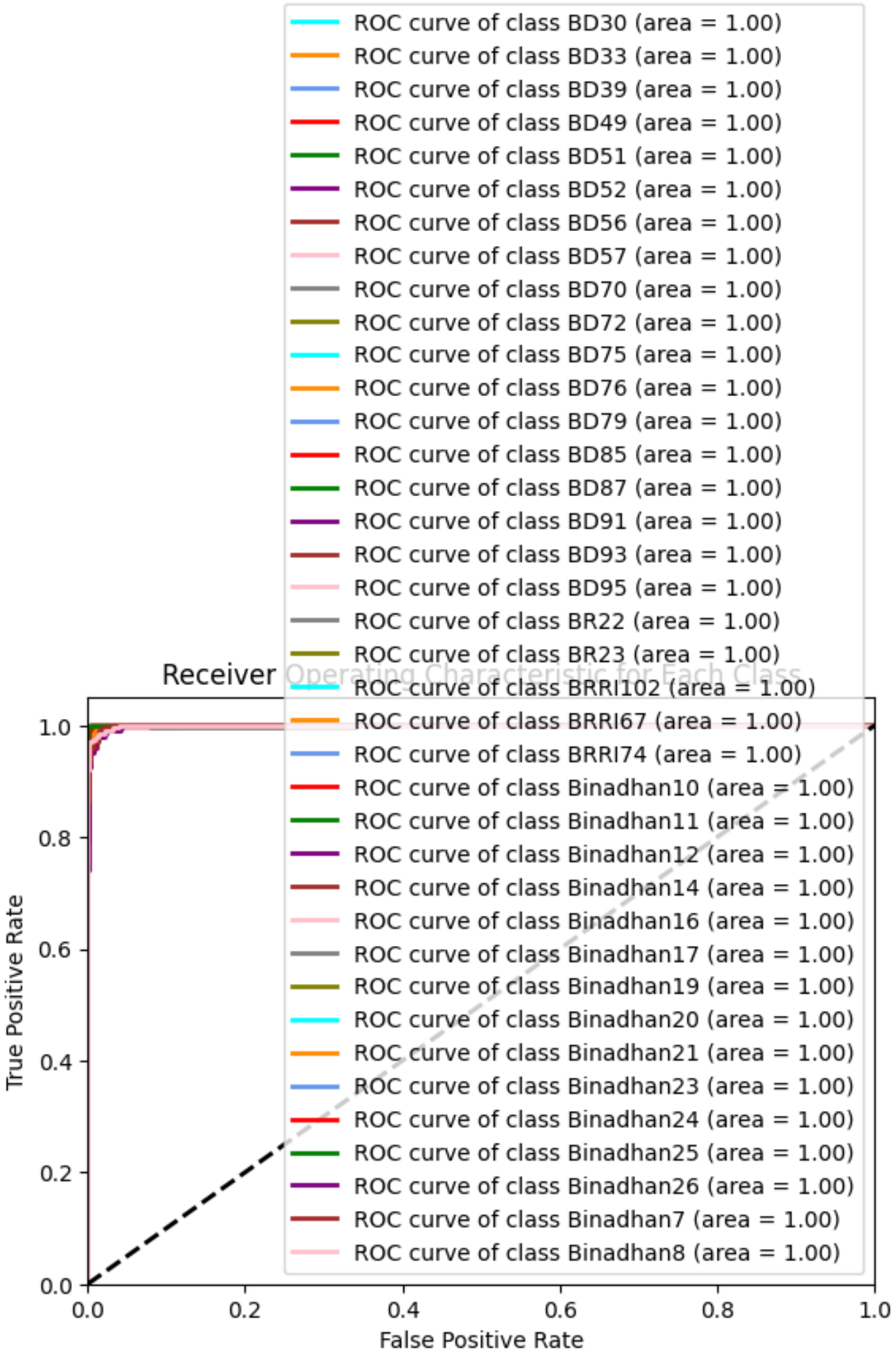

Fig. 6. Receiver-operating characteristic curve (ROC) of Ensemble Model

Fig. 7 displays a sample of the Ensemble Model’s performance on the test dataset. Since the Ensemble Model was our best model, we integrated XAI with it. The heatmap generated by Grad-CAM explainable AI is exhibited in Fig. 8. The area that is marked with red is the region that is mostly responsible for the model to predict it as BD93 class. The importance of orange areas for influencing the prediction si medium. The areas with no effect are marked in blue, areas with very little effect on model prediction are marked with green and areas slightly more important than those are marked in yellow. The heatmap reveals that the model considers not only the outer shape of the rice grain but also the internal structural features, which play a significant role in distinguishing between different rice variants.

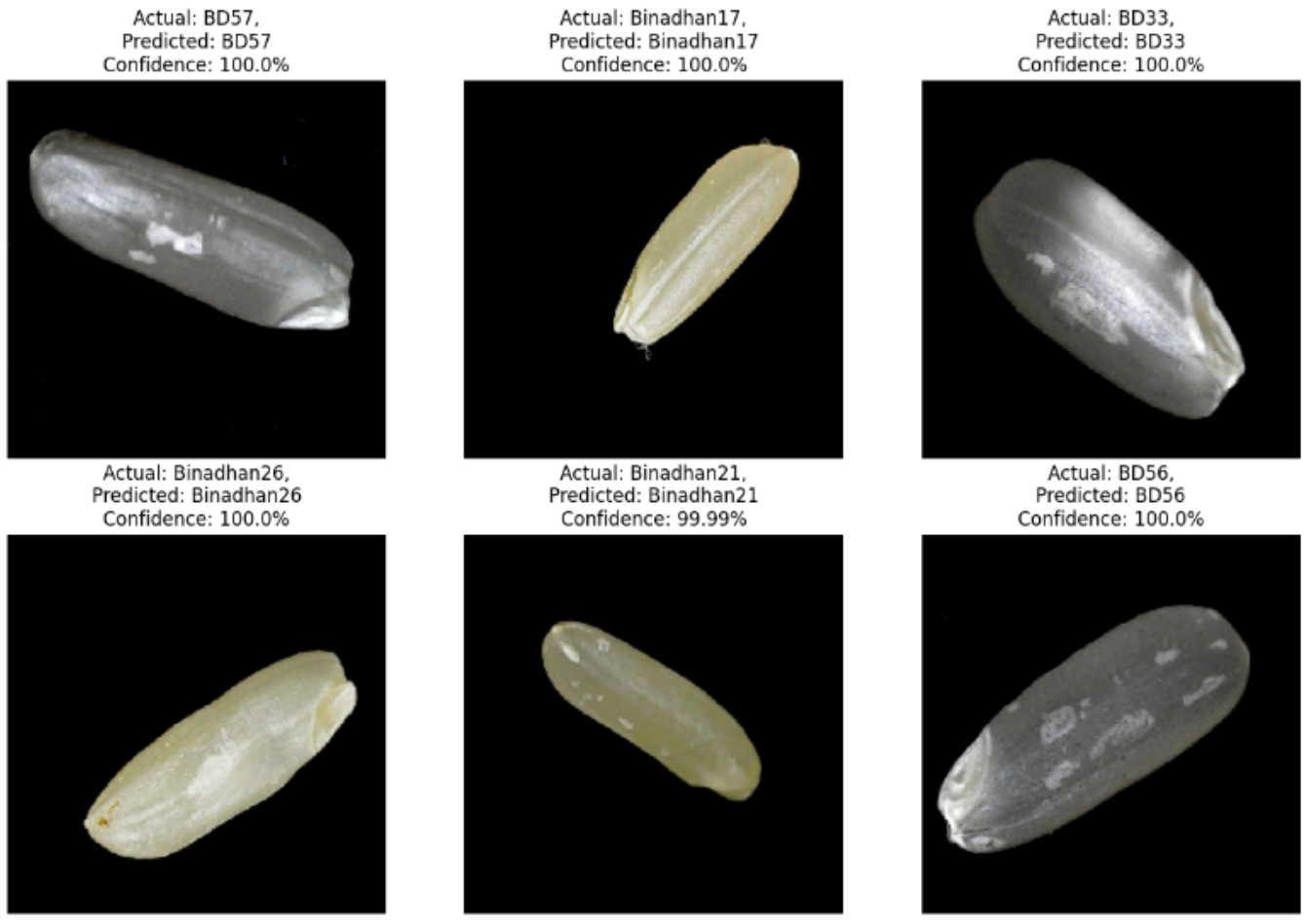

Fig. 7. A sample of the Ensemble Model’s prediction on the test set

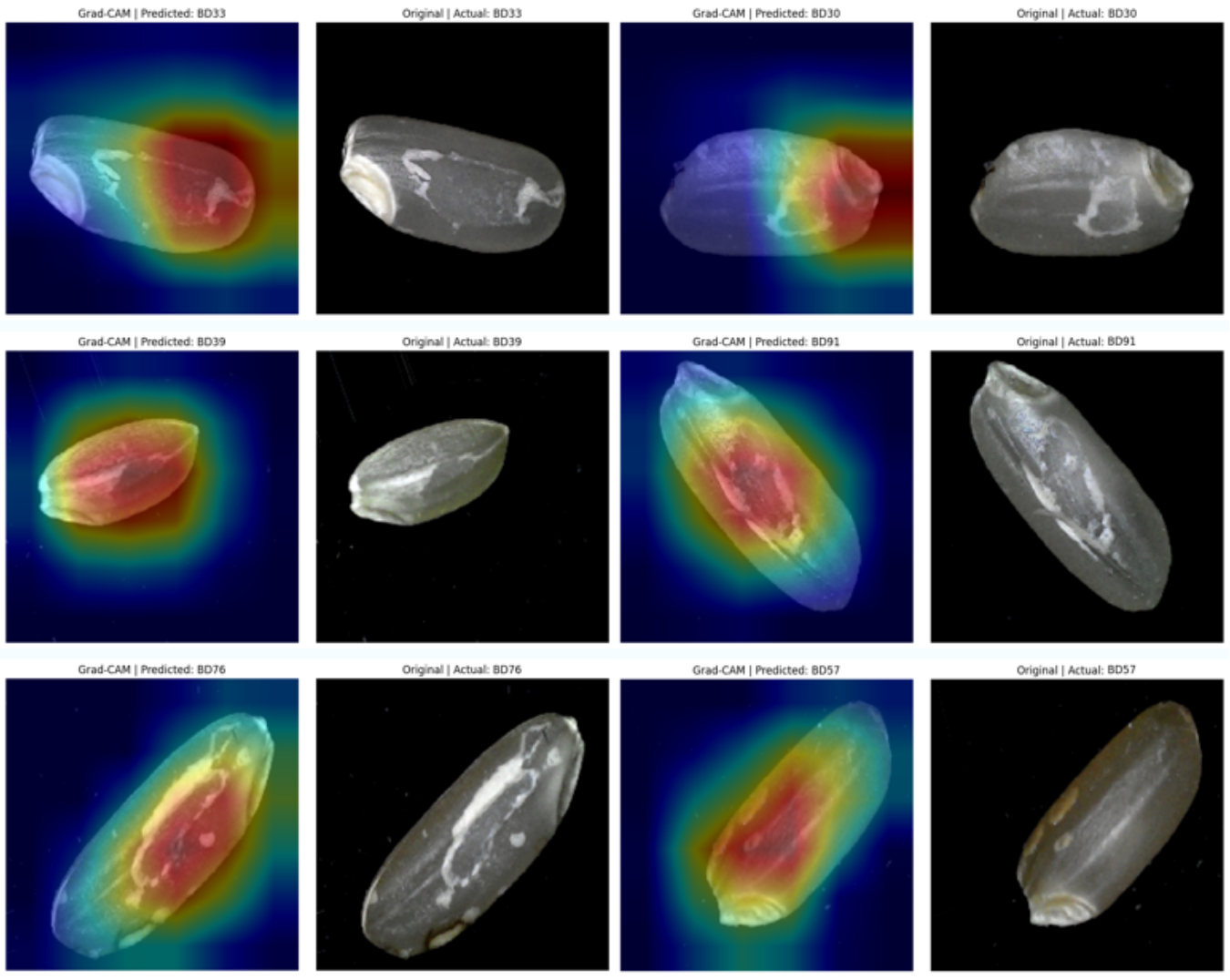

Fig. 8. Grad CAM heatmap on an image from test set

A comparison of our work with existing works is presented in Table III. Our proposed model classified more classes with better accuracy than Lv’s [7] and Kaltia’s [8] studies. Although Koklu’s [9] proposed model achieved an impressive accuracy of 100%, it was only for five classes. Xi [10] and Verma’s [11] research also considered only five different variants of rice. Although Verma’s [11] proposed model Efficient-b1 achieved very high accuracy, it’s unlikely that it would be able to outperform our Ensemble Model. Our Ensemble model also utilizes an EfficientNet model, but the model performance on its own isn’t as good as the Ensemble Model. The Ensemble Model outperformed all those models when they were deployed exclusively. Also, no other previous work in this field integrated XAI. Our integration of XAI into our proposed model is another important feature of our study.

TABLE-III. Comparison with Previous works

| Reference | Models | Number of Class | Accuracy (%) | XAI |
| --- | --- | --- | --- | --- |
| [7] | ConvNext | 5 | 94.69 | No |
| [8] | CNN | 5 | 96 | No |
| [9] | CNN | 5 | 100 | No |
| [10] | Fully Connected Neural Network | 5 | 99.48 | No |
| [11] | Efficient-b1 | 5 | 99.87 | No |
| Proposed Model | Ensemble Model (Soft Voting) | 38 | 99.59 | Grad-CAM |

## V. CONCLUSION

Accurate identification of different variants of rice is crucial for both quality and for agriculture research that can be more efficient by automation. To achieve that goal, a dataset with 19,000 images of 38 classes was utilized for this study. After rigorous preprocessing and dataset refinement, we engineered a novel ensemble model integrating fine-tuned DenseNet201, InceptionV3, and EfficientNetB4 architectures. Each base model was enhanced by freezing convolutional layers, appending a custom model on top, and conducting systematic hyperparameter tuning. The Ensemble model achieved the highest accuracy of 99.59% by leveraging soft voting to surpass individual model performance by 3-5%, demonstrating superior generalizability. Grad-CAM, an Explainable AI method, was integrated with the Ensemble Model to ensure model interpretability. Future research could focus on enhancing the dataset by incorporating a broader diversity of rice variants, which could improve the model’s generalizability to underrepresented species. Additionally, deploying the system in real-world scenarios could validate its practicality. For instance, developing a dynamic classification tool that processes real-time video feeds, extracts frames, and automates rice variant identification. Such an implementation could integrate edge-compatible hardware to enable on site quality control.